\documentclass{article}
\usepackage{colm2024_conference}
\usepackage{numericbridge}
\usepackage{booktabs}
\usepackage{array}
\usepackage{multirow}
\usepackage{amsmath}
\usepackage{enumitem}
\usepackage{tabularx}
\usepackage{makecell}
\usepackage{colortbl}
\usepackage{pifont}
\title{NumericBridge: Mitigating Numerical Discrepancies\texorpdfstring{\\[3pt]}{ }in Existing GPU and NPU Stacks at Scale}
\author{%
  Xinyuan Xie\textsuperscript{2,6,*}\quad
  Zheng Yu\textsuperscript{1,3,4,*}\quad
  Ruijie Zhang\textsuperscript{1,2,*}\quad\\
  Yibo Feng\textsuperscript{1}\quad
  Peizheng Yuan\textsuperscript{5}\quad
  Yexing Zhang\textsuperscript{5}\quad
  Xinfei Deng\textsuperscript{5}\quad
  Shuncai Wang\textsuperscript{5}\quad
  Liang Zhang\textsuperscript{3,\ensuremath{\dagger}}\quad\\
  Tian Ding\textsuperscript{4,7,\ensuremath{\dagger}}\quad
  Xiang Li\textsuperscript{4,\ensuremath{\dagger}}\quad
  Bingyi Jing\textsuperscript{1,2,\ensuremath{\dagger}}\quad
  Benyou Wang\textsuperscript{1,2,\ensuremath{\dagger}}%
}
\newcommand{\reportaffiliations}{%
  \textsuperscript{1}\,Shenzhen Loop Area Institute\qquad
  \textsuperscript{2}\,The Chinese University of Hong Kong, Shenzhen\qquad
  \textsuperscript{3}\,Sun Yat-sen University\\
  \textsuperscript{4}\,Shenzhen Research Institute of Big Data\qquad
  \textsuperscript{5}\,Huawei\qquad
  \textsuperscript{6}\,China Merchants Lion Rock AI Lab\qquad
  \textsuperscript{7}\,Autokernel
}
\newcommand{\reportauthornotes}{%
  \begingroup
    \renewcommand{\thefootnote}{\fnsymbol{footnote}}%
    \footnotetext[1]{These authors contributed equally and are listed in alphabetical order by surname.}%
    \footnotetext[2]{Corresponding authors.}%
  \endgroup
}

\newcommand{\reportprojecturl}{https://github.com/FreedomIntelligence/NumericBridge}
\newcommand{\reportcommunityurl}{https://numericbridge.com/}
\date{December 2026}
\hypersetup{
  pdftitle={NumericBridge: Mitigating Numerical Discrepancies in Existing GPU and NPU Stacks at Scale},
  pdfauthor={Xinyuan Xie, Zheng Yu, Ruijie Zhang, Yibo Feng, Peizheng Yuan, Yexing Zhang, Xinfei Deng, Shuncai Wang, Liang Zhang, Tian Ding, Xiang Li, Bingyi Jing, Benyou Wang}
}

\begin{document}
\maketitle

\begin{abstract}
Moving large language models between existing GPU and NPU stacks can change
their predictions and parameter updates. For AI infrastructure engineers,
reproducing, diagnosing, and fixing these discrepancies across software
versions can be time-consuming. Users with limited NPU experience may be
unsure what to change when their results differ from a GPU baseline.
We introduce NumericBridge, an
open-source framework for diagnosing and mitigating numerical discrepancies
across inference, supervised fine-tuning, and reinforcement learning. Given a
single natural-language request, an agent can autonomously adapt both
environments, run experiments, identify the cause, implement and verify a fix,
and draft an upstream pull request. We also establish an open community where
developers extend shared cases with new measurements, tests, and fixes that
agents can reuse in later investigations. By December 2026, the
NumericBridge community had documented 1,109 cases, 677 issues, and 279
validated repairs. Contributors had also submitted 45 pull and merge requests
to 21 upstream projects, with~three~already~merged.
\end{abstract}

\section{Introduction}

A large language model (LLM) can make \hyperref[app:case-loader]{different
next-token predictions} on stacks built for graphics processing units
(GPUs) and neural processing units (NPUs), even with the same checkpoint
and prompt. A change in batch size \citep{yuan2025inference} or
a faulty operator implementation \citep{wen2025gap} can alter model
outputs. During training, \hyperref[app:case-sft]{different parameter
updates} change the starting point for the next step.

\begin{wrapfigure}[21]{r}{0.48\linewidth}
  \centering
  \includegraphics[width=\linewidth]{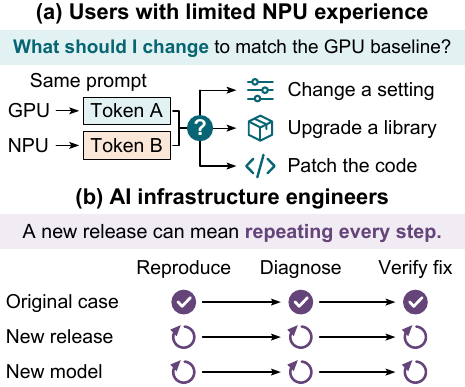}
  \caption{\textbf{Two challenges in numerical alignment.}
  (a)~Choosing a fix can require detailed knowledge of both stacks.
  (b)~Engineers may need to repeat the same checks across models
  and software versions.}
  \label{fig:user-challenges}
\end{wrapfigure}
When training or deploying LLMs on NPUs
\citep{feng2025mindspeedrl,yu2026ascend}, users need to check whether
their results match a GPU baseline within tolerance. If a discrepancy
exceeds that tolerance, users with limited NPU experience may be unsure
whether to change a setting, upgrade a library, or patch the code
(Figure~\ref{fig:user-challenges}a). AI infrastructure engineers
may need to reproduce and diagnose the same discrepancy across models and
software versions, then verify that a fix works in each affected
configuration (Figure~\ref{fig:user-challenges}b).

A user can describe a discrepancy in natural language and ask an agent
to diagnose it \citep{ascend2026msagent}. An engineer could ask a coding
agent to implement a fix and verify it across releases. Yet without
access to earlier investigations, the agent may repeat another team's
work. It needs to know which configurations were affected, which tests
exposed the discrepancy, and which fixes worked.

We introduce \href{\reportprojecturl}{\textbf{NumericBridge}}, an
open-source framework for diagnosing and mitigating numerical
discrepancies across existing GPU and NPU stacks. It combines an
end-to-end workflow for coding agents with a public case library. Given a
single natural-language request, an agent can autonomously adapt both
environments, run experiments to identify the cause of a discrepancy,
implement a fix, and verify it on the original workload. For library
defects, the agent can also draft an upstream pull request.

We also establish an \href{\reportcommunityurl}{open community} where
developers share cases that document the configurations they tested, the
results they observed, and any fixes they verified. An agent
investigating a similar discrepancy can retrieve a case, rerun its tests,
and check whether the same fix applies to the user's stacks. With the
user's consent, the agent can submit new results for review. A case can
then show which library versions needed a patch and which passed the same
test without it.

We analyze a sample of \hyperref[sec:project-results]{145 community
cases} spanning inference, supervised fine-tuning (SFT), and
reinforcement learning (RL). In some cases, a configuration change or a
library upgrade was enough to pass the relevant checks. In others,
developers patched the code and verified the fix.

We make three contributions.
\begin{itemize}[leftmargin=1.4em, itemsep=2.5pt, topsep=3pt, parsep=0pt, beginpenalty=10000]
  \item \textbf{An end-to-end agentic framework for resolving numerical discrepancies.}
  We release \hyperref[sec:method]{NumericBridge}, which enables a coding
  agent to produce a tested patch, a verification report, and a draft
  pull request from a single natural-language request. With the user's
  consent, NumericBridge maintainers review the draft and decide whether
  to submit it upstream.
  \item \textbf{An open community for sharing diagnostic findings.}
  Anyone can \href{https://numericbridge.com/\#/cases}{search for cases}
  by model, hardware, software library, and task. Users can contribute
  new cases, propose fixes, and add tests or measurements to existing
  cases.
  \item \textbf{A ready-to-use case library for numerical alignment.}
  The library contains \hyperref[sec:community]{1,109 cases}, 677
  documented issues, and 279 validated repairs. Users and agents can
  immediately draw on tests and fixes for inference, SFT, and RL across
  NVIDIA GPU and Ascend NPU stacks. By 16 December 2026, contributors had
  submitted \hyperref[tab:upstream-contributions]{45 pull and merge
  requests} to 21 upstream projects. Maintainers had merged
  \hyperref[sec:upstream]{three fixes}, one each in Transformers, AReaL,
  and Megatron Bridge. Hugging Face released our checkpoint-loading fix in
  \href{https://github.com/huggingface/transformers/releases/tag/v5.24.1}{Transformers~5.24.1}.
\end{itemize}

\section{Motivation}
\label{sec:motivation}

\begin{figure}[H]
\centering
\includegraphics[width=\linewidth]{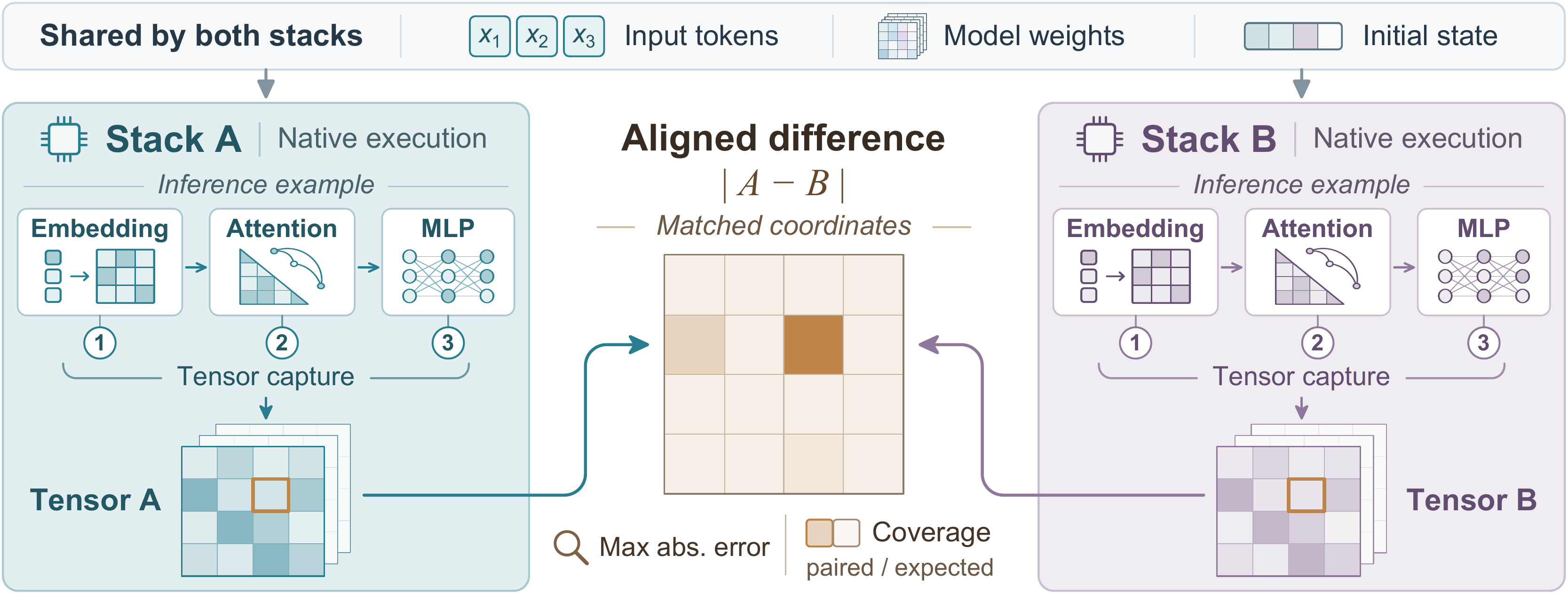}
\caption{Comparing intermediate tensors across two native stacks. The
runs start from matched inputs, weights, and state. Numbered observations
follow the embedding, attention, and MLP stages. Each cell in the central
grid shows the absolute difference at one shared logical coordinate.}
\label{fig:paired-comparison}
\end{figure}

\textbf{Background.}
Comparing intermediate tensors can help locate the layer where two
runs diverge \citep{pham2019cradle}. On existing GPU and NPU stacks,
the same tensor can have different layouts. For example, one stack may
keep an attention tensor on a single GPU while the other partitions it
across several NPUs. We pair elements by logical coordinate after
accounting for sharding, replication, and padding. For values $y_i$ and
$\hat y_i$ at coordinate $i$, the absolute difference is
\[
  \Delta_i = \lvert y_i - \hat y_i \rvert .
\]
Figure~\ref{fig:paired-comparison} illustrates the comparison at successive
layers. An attention block may receive different inputs, and its
implementations may also produce different outputs from the same input.
Both effects can occur together. \hyperref[sec:cross-stack-alignment]{Replaying
both implementations} on a common input checks whether their outputs
still differ.

For inference, we compare scores for the same token given an identical
prefix. For SFT, we compare \hyperref[app:case-sft]{gradients and stored
updates} for the same parameters at the same step. In RL, we match each
action to its history and reward because both affect the policy update
\citep{schulman2017ppo}.

\noindent\begin{minipage}[t]{.49\linewidth}\vspace{0pt}
\textbf{Sources of numerical differences.}
We group possible sources into three layers
(Figure~\ref{fig:discrepancy-sources}). At the software level, two stacks
may load different weights or mask different tokens
(Table~\ref{tab:verified-repairs}). Operator implementations and hardware
can change the order of addition and thus the value of a floating-point
sum \citep{higham1993summation,xie2025fprev}. The order can depend
on batch size \citep{yuan2025inference} or on how a reduction is split
across GPUs \citep{zhang2026tbik}. Even with identical inputs, results
can vary across devices or software releases
\citep{pytorch2026numerical,pytorch2026reproducibility}.
Changing one setting on a fixed device can expose a discrepancy
without identifying its cause (Section~\ref{sec:within-stack}).
An output mismatch alone does not tell a user whether to change a
setting, upgrade a library, or patch the code.
\end{minipage}\hfill%
\begin{minipage}[t]{.48\linewidth}\vspace{0pt}
\centering
\includegraphics[width=\linewidth,trim=33bp 46bp 33bp 59bp,clip]{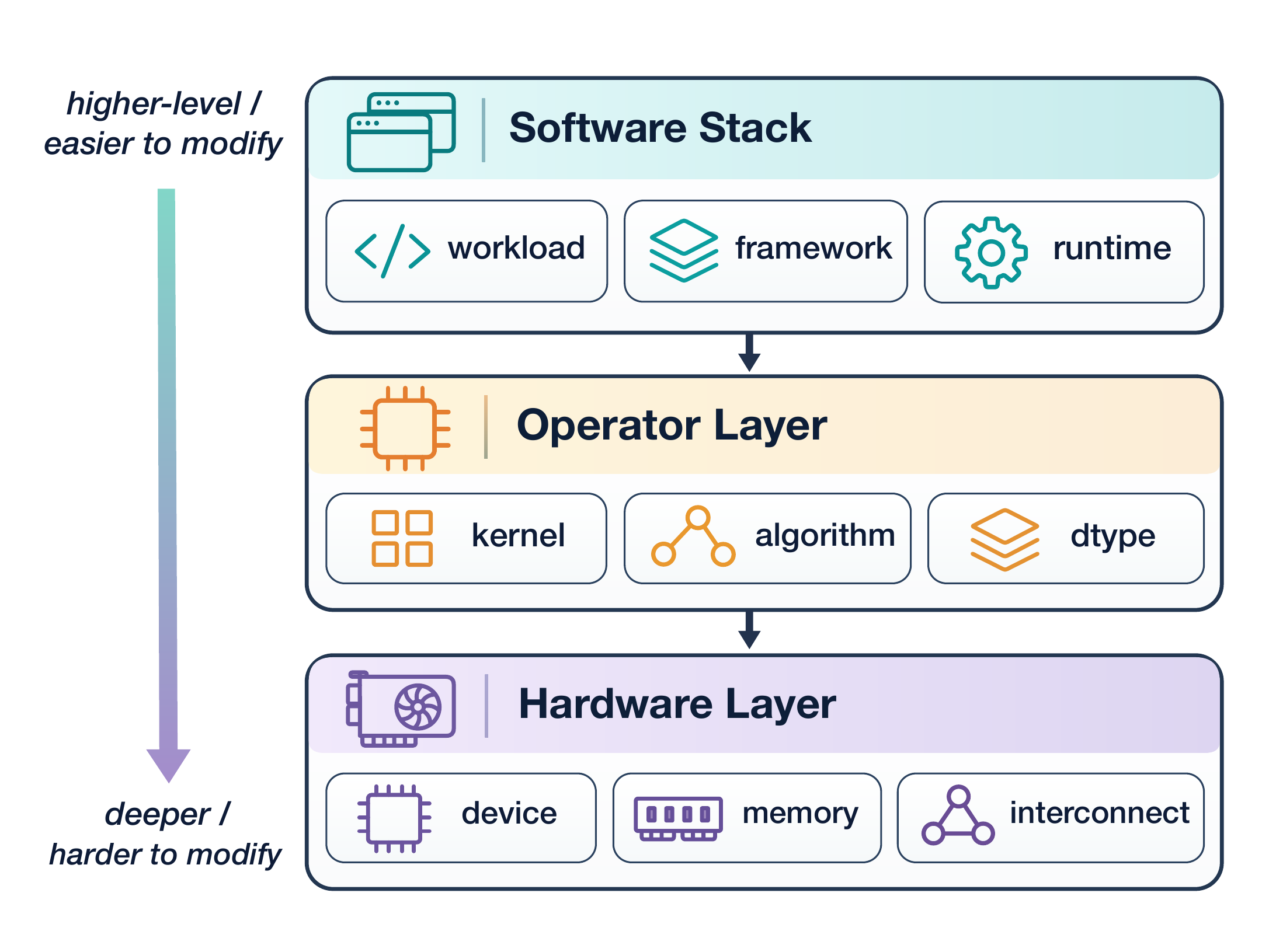}
\captionsetup{font=small,justification=raggedright,singlelinecheck=false,skip=3pt,hypcap=false}
\captionof{figure}{Software, operators, and hardware jointly determine how a workload executes.}
\label{fig:discrepancy-sources}
\end{minipage}\par

\textbf{From a discrepancy to a pull request draft.}
Resolving a discrepancy spans environment preparation, numerical
comparison, diagnosis, repair, and verification.
Table~\ref{tab:related-capabilities} compares numerical tools and their
support for collaboration.
\href{https://github.com/IDSLab-SKKU/NADPE/tree/main/NADPE_examples/cross_arch}{NADPE}
studies accumulation in quantized GPU inference \citep{kim2026nadpe}.
TrainBridge uses GPU compilation evidence to guide
\href{https://github.com/zhaoyiyidan/modded-nanogpt-npu/pull/1}{NPU training optimization}
\citep{chen2026trainbridge}. CANNBot lets developers
\href{https://gitcode.com/cann/cannbot-knowledge/blob/master/recipes/contribute_knowledge.md}{share solutions}
in a knowledge base \citep{cann2026cannbot}. NumericBridge connects
these stages in an agentic workflow that starts from a single
natural-language request. The agent uses each result to choose the next
experiment or code change, allowing users with limited NPU experience to
delegate the investigation.
For library defects, the agent can also prepare a pull request draft with
a reproducer, regression tests, and measurements before and after the fix.

\begin{table}[!htb]
\centering
\scriptsize
\newcommand{\nbYes}{\textcolor[HTML]{1B7041}{\ding{51}}}
\newcommand{\nbNo}{\textcolor[HTML]{AD303B}{\ding{55}}}
\captionsetup{font=footnotesize,skip=4pt}
\caption{Hardware coverage and support for sharing numerical checks and repairs.
Icons cover reference and target devices. \textit{Agnostic} denotes
hardware-independent tools. PR support includes documented workflows for
drafting or submitting pull requests. \textsuperscript{*}CANNBot's
\href{https://gitcode.com/cann/cannbot-knowledge/blob/master/recipes/contribute_knowledge.md}{PR workflow}
covers contributions to its knowledge base.}
\label{tab:related-capabilities}
\newcommand{\nbhwamd}{\includegraphics[height=2.3mm]{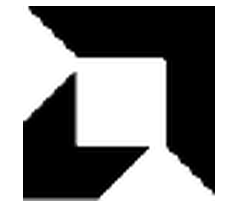}}
\newcommand{\nbhwapple}{\includegraphics[height=2.3mm]{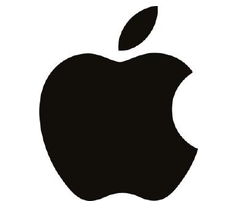}}
\newcommand{\nbhwascend}{\includegraphics[height=2.3mm]{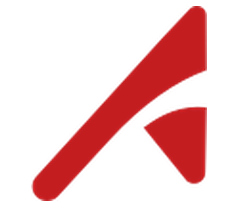}}
\newcommand{\nbhwintel}{\includegraphics[height=2.3mm]{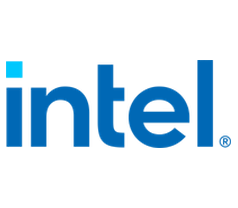}}
\newcommand{\nbhwmoorethreads}{\includegraphics[height=2.3mm]{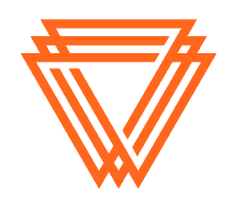}}
\newcommand{\nbhwnvidia}{\includegraphics[height=2.3mm]{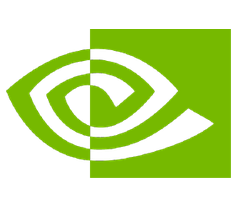}}
\newcommand{\nbcpu}{\begingroup\setlength{\unitlength}{0.075mm}%
\begin{picture}(32,32)\color{reportink}\linethickness{0.45pt}%
\put(6,6){\framebox(20,20){\rule{0.7mm}{0.7mm}}}%
\multiput(10,1)(6,0){3}{\line(0,1){5}}\multiput(10,26)(6,0){3}{\line(0,1){5}}%
\multiput(1,10)(0,6){3}{\line(1,0){5}}\multiput(26,10)(0,6){3}{\line(1,0){5}}%
\end{picture}\endgroup}
\setlength{\tabcolsep}{4pt}%
\setlength{\aboverulesep}{0.25ex}\setlength{\belowrulesep}{0.25ex}%
\begin{tabularx}{\linewidth}{l >{\centering\arraybackslash}X >{\centering\arraybackslash}X >{\centering\arraybackslash}X}
\toprule
\textbf{Method} & \makecell[tc]{\textbf{Hardware}\\\textbf{scope}} & \makecell[tc]{\textbf{Upstream}\\\textbf{PR support}} & \makecell[tc]{\textbf{Community}\\\textbf{sharing}} \\
\midrule
\multicolumn{4}{c}{\cellcolor{black!5}\itshape Diagnostic tools and studies} \\
CRADLE \citep{pham2019cradle} & Agnostic & \nbNo & \nbNo \\
Mind the Gap \citep{wen2025gap} & \mbox{\nbhwnvidia{}\,\nbhwamd{}\,\nbhwintel{}\,\nbhwascend{}\,\nbhwapple{}} & \nbNo & \nbNo \\
FPRev \citep{xie2025fprev} & Agnostic & \nbNo & \nbNo \\
PyTorch Accuracy Minifier \citep{pytorch2025minifier} & Agnostic & \nbNo & \nbNo \\
ONNX Runtime Quantization Debug \citep{microsoft2026ortquantdebug} & Agnostic & \nbNo & \nbNo \\
Transformer Engine Precision Debug \citep{nvidia2025teprecisiondebug} & \nbhwnvidia{} & \nbNo & \nbNo \\
SLAI RL Diagnosis \citep{slai2026rldiagnosis} & Agnostic & \nbNo & \nbNo \\
\href{https://github.com/NVIDIA/TensorRT/blob/7fe18f085276e1e1dd1f872c5b6568143b31b57d/tools/Polygraphy/polygraphy/backend/onnxrt/loader.py\#L53}{Polygraphy}
  \citep{nvidia2026polygraphy} & \mbox{\nbhwnvidia{}\,\nbcpu} & \nbNo & \nbNo \\
\href{https://gitcode.com/Ascend/msprobe/blob/master/docs/en/quick_start/pytorch_quick_start.md}{MindStudio Probe}
  + Agent \citep{ascend2026msagent} &
  \mbox{\nbhwnvidia{}\,\nbhwascend{}\,\href{https://gitcode.com/Ascend/msprobe/blob/master/docs/en/quick_start/pytorch_minimal_quick_start.md}{\nbcpu}}
  & \nbNo & \href{https://gitcode.com/Ascend/msprobe/blob/master/docs/en/best_practices/README.md}{\nbYes} \\
\midrule[.3pt]
\multicolumn{4}{c}{\cellcolor{black!5}\itshape Numerical mitigation and error reduction} \\
ExBLAS \citep{iakymchuk2015exblas} & \nbhwintel{}\,\nbhwamd{}\,\nbhwnvidia{} & \nbNo & \nbNo \\
Tensor Core error correction \citep{ootomo2022tensorcores} & \nbhwnvidia{} & \nbNo & \nbNo \\
LiteRT Quantization Debugger \citep{google2026litertdebug} & Agnostic & \nbNo & \nbNo \\
NNCF Accuracy Control \citep{intel2025nncfaccuracy} & Agnostic & \nbNo & \nbNo \\
Batch-invariant inference \citep{he2025batchinvariance} & \nbhwnvidia{} & \nbNo & \nbNo \\
LayerCast \citep{yuan2025inference} & \nbhwnvidia{} & \nbNo & \nbNo \\
TBIK \citep{zhang2026tbik} & \nbhwnvidia{} & \nbNo & \nbNo \\
CertiSum \citep{rhyner2026certisum} & \nbhwamd{}\,\nbhwnvidia{} & \nbNo & \nbNo \\
VeXact \citep{zhong2026mismatch} & \nbhwnvidia{} & \nbNo & \nbNo \\
\midrule[.3pt]
\multicolumn{4}{c}{\cellcolor{black!5}\itshape Cross-stack studies and workflows} \\
Cross-Backend Model Checker \citep{li2025crossbackend} & Agnostic & \nbNo & \nbNo \\
NADPE \citep{kim2026nadpe} & \nbhwnvidia{} & \nbNo & \nbNo \\
TrainBridge \citep{chen2026trainbridge} & \mbox{\nbhwnvidia{}\,\nbhwascend{}} & \nbNo & \nbNo \\
CANNBot \citep{cann2026cannbot} & \nbhwascend{} & \nbYes\textsuperscript{*} & \nbYes \\
\midrule
\rowcolor{reportteal!9}\textbf{NumericBridge} & \mbox{\nbhwnvidia{}\,\nbhwascend{}\,\nbhwmoorethreads{}\,\nbcpu} & \nbYes & \nbYes \\
\bottomrule
\end{tabularx}
\par\vspace{2pt}\scriptsize\raggedright
\nbhwnvidia{}\,NVIDIA GPUs\quad \nbhwascend{}\,Ascend NPUs\quad \nbhwmoorethreads{}\,Moore Threads GPUs\quad \nbcpu\,CPU\quad \nbhwamd{}\,AMD\quad \nbhwintel{}\,Intel\quad \nbhwapple{}\,Apple\par
The symbols \mbox{\nbYes\ and \nbNo} indicate whether the cited sources
document the capability. The \href{https://numericbridge.com/\#/cases}{case library} lists tested configurations.\par
\end{table}

\textbf{Reusing a test across deployments.}
A fix may reach one deployment through a library upgrade and another
through a backport. Recording the model, backend, and tolerances helps
other teams reproduce a comparison \citep{li2025crossbackend}. To avoid
repeating the diagnosis, they also need to know which versions required
a patch. The \href{\reportcommunityurl}{NumericBridge community} links reusable
tests and fixes to tested configurations (Section~\ref{sec:community}).
Our \hyperref[app:case-loader]{checkpoint-loader case} compares sampled
expert weights with the checkpoint and measures next-token agreement
on fixed prefixes. The regression test merged into
\href{https://github.com/huggingface/transformers/pull/51042}{Transformers}
uses a small CPU tensor to check whether the loader selects the correct
rows for a shard (Section~\ref{sec:upstream}). Engineers and agents can
rerun this test across library versions without the original checkpoint.
With the user's consent, the agent can contribute new results to the case.
\clearpage

\section{Cross-Stack Numerical Alignment with NumericBridge}
\label{sec:method}

\begin{figure}[h]
\centering
\includegraphics[width=0.78\linewidth]{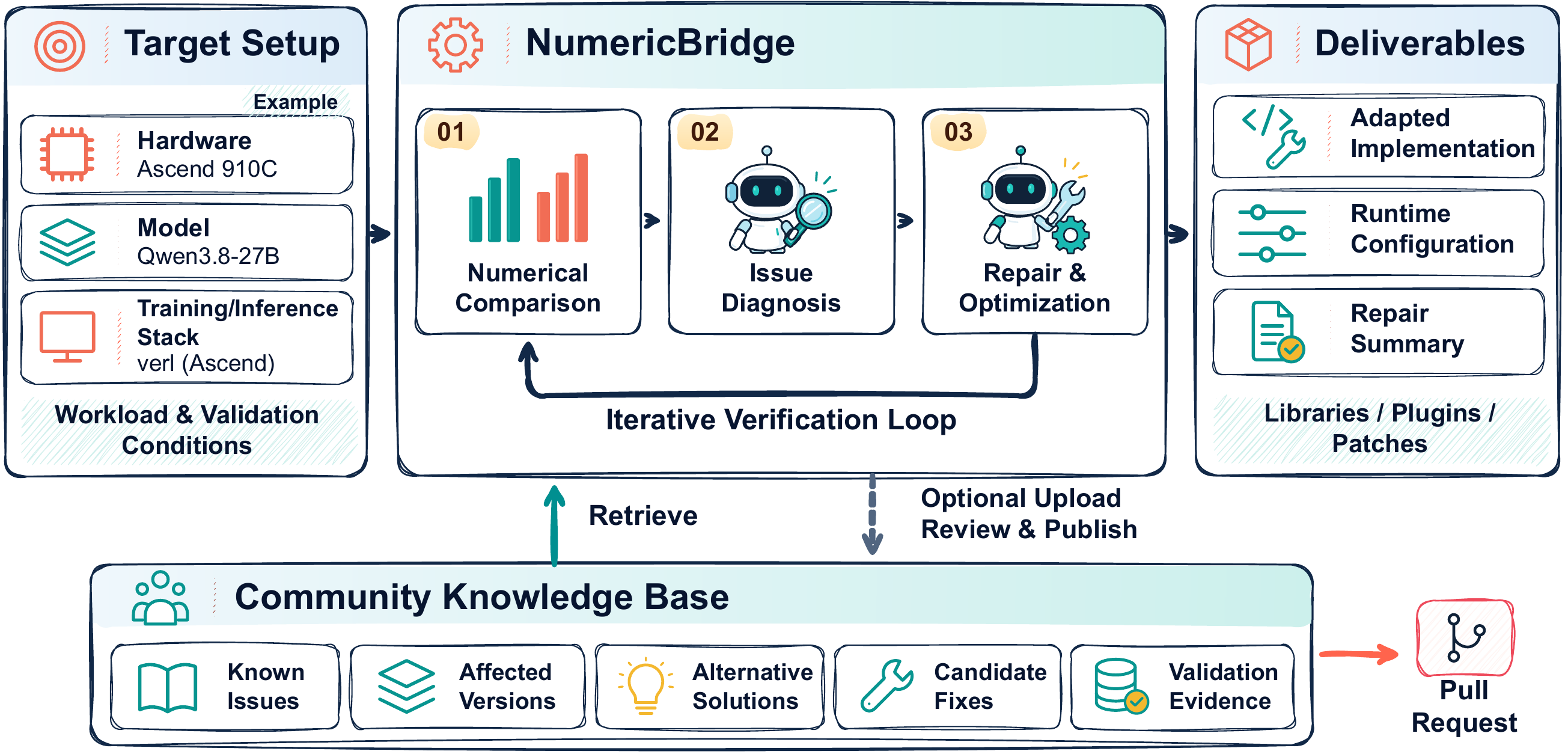}
\caption{The verification loop tests proposed changes against the original
baseline. The local package includes the implementation, configuration,
and repair summary. The agent can retrieve related cases from the
community library and, with permission, submit new evidence for review.}
\label{fig:overview}
\end{figure}

Figure~\ref{fig:overview} summarizes NumericBridge's end to end workflow.
Given a single natural language request, a coding agent prepares both
environments, runs numerical comparison, diagnoses discrepancies, and
verifies candidate fixes against the original workload. Along the way,
it can retrieve prior cases from the community library, share new
verified findings with user permission, and draft pull requests for
library defects. Sections~\ref{sec:upstream} and~\ref{sec:community}
detail the upstream and community workflows.

\subsection{Task Definition}
\label{sec:task-definition}

\paragraph{Objective.}
NumericBridge compares two native runs of the same workload across
inference, supervised fine tuning (SFT), reinforcement learning (RL),
and diffusion or video generation. Either stack may require a fix. A
workload passes when discrete outputs match identically and numerical
differences stay within tolerance. Before execution starts,
NumericBridge locks the workload, baseline runtime, and versioned
acceptance rules, and keeps them unchanged across all candidate fixes
and resumed runs.

\paragraph{Inputs.}
The user gives a natural language request naming the model, target
hardware and software stacks, workload, acceptance requirements, and
available resources. The system prepares both environments
independently and records software versions, devices, data types,
tensor layouts, and any intentional setup differences.

\paragraph{Outputs.}
The agent delivers a local package containing the adapted code, plugin,
or patch, its runtime configuration, and a verification report. The
report separates focused regression tests, single operator errors
against a double precision (FP64) reference, and full results on the
original workload. It also lists software versions, test coverage, and
any checks that could not run. For library defects, the agent drafts a
pull request for maintainer review.

\subsection{Cross-Stack Alignment}
\label{sec:cross-stack-alignment}

\paragraph{Step 1. Numerical Comparison.}
Precision Compare runs both native stacks from identical inputs,
weights, and starting state. Because the two stacks may split,
replicate, or pad tensors differently, it maps elements onto shared
logical positions before computing differences
(Figure~\ref{fig:paired-comparison}), and repeats the run on each stack
alone to measure normal variation. Task specific metrics and thresholds
are specified in the default
\href{https://github.com/FreedomIntelligence/NumericBridge/blob/dec3f63f7d7b35b64fabaafd10a9768f2ad2d235/skills/precision-compare/references/acceptance.md}{acceptance profile}
and Section~\ref{sec:poc-setup}, covering next token predictions in
inference \citep{kwon2023pagedattention}, gradients and parameter
updates in SFT \citep{loshchilov2019decoupled}, live rollouts and
replayed trajectories in RL
\citep{schulman2017ppo,feng2025mindspeedrl,zhong2026mismatch}, and
latents and frame quality in diffusion and video generation. All
comparisons are judged and routed under the locked rules:
\begin{itemize}[leftmargin=1.4em, itemsep=1.5pt, topsep=2pt, parsep=0pt]
  \item \textbf{Exact checks.} Discrete quantities such as token IDs,
  masks, rule rewards, valid counts, and optimizer events must match
  identically.
  \item \textbf{Numerical tolerances.} Continuous metrics must remain
  within fixed bounds for the active data type. Quantized paths outside
  the default profile report measured values without a formal pass
  verdict.
  \item \textbf{Next steps.} Passing runs proceed to delivery or
  optional operator tuning in Step~3. Runs failing only from normal
  variation are stabilized first, incomplete runs collect missing
  observations, and any real mismatch enters Step~2.
\end{itemize}

\paragraph{Step 2. Issue Diagnosis.}
When Step~1 finds a real mismatch or reproducible crash, Precision
Repair first retrieves similar community cases and clears obvious setup
mismatches, then narrows the root cause across the three layers in
Figure~\ref{fig:discrepancy-sources}:
\begin{itemize}[leftmargin=1.4em, itemsep=1.5pt, topsep=2pt, parsep=0pt]
  \item \textbf{Check runtime sensitivity.} Holding code fixed on a
  single device, the agent varies execution settings such as chunking
  or restarts (Section~\ref{sec:within-stack}) to separate runtime
  variation from implementation differences.
  \item \textbf{Trace and replay.} The agent traces forward from the
  last matching logical observation to the first diverging step and
  replays both stacks on identical inputs, separating a local fault
  from upstream error propagation.
  \item \textbf{Check against FP64.} Recomputing the isolated step in
  FP64 as an independent reference shows whether Stack~A deviates,
  Stack~B deviates, or both face a shared low precision limit.
\end{itemize}

\paragraph{Step 3. Repair and Optimization.}
Once the cause is localized, Precision Repair changes one factor at a
time on the affected stack. It tries simpler fixes before invasive
ones, moving from configuration and precision settings to known patches
or library upgrades, and finally source edits. Every candidate must
clear two gates: a focused regression test that fails on the baseline
and passes after the change, followed by rerunning Step~1 on the full
original workload under the same locked rules. Any remaining failure
reopens Step~2.

When an implicated operator still exceeds its expected FP64 error
bound, or when optimization is explicitly requested, Operator Optimize
tests precision settings, alternative backends, and upstream fixes on
the captured inputs before writing a custom kernel
(\href{https://github.com/FreedomIntelligence/NumericBridge/blob/dec3f63f7d7b35b64fabaafd10a9768f2ad2d235/skills/operator-optimize/SKILL.md}{operator optimization guide}).
Because reducing one operator's local error can break prior error
cancellation and widen the overall gap, every promising variant is
retested on the original workload, with numerical agreement, speed, and
memory reported separately.

\subsection{Community Knowledge Base and Upstream Contributions}
\label{sec:knowledge-base}

Because models, libraries, and drivers change over time, a verified fix
may stop working or become unnecessary in a later release.
NumericBridge links local verification with a shared case library and
an upstream contribution process.

\paragraph{Recording a case.}
Before delivery, the agent labels each finding by root cause, such as a
library defect, precision policy, environment difference, or adapter
issue, and notes any unexplained gap. With user permission, the
\href{https://github.com/FreedomIntelligence/NumericBridge/blob/dec3f63f7d7b35b64fabaafd10a9768f2ad2d235/skills/numericbridge/references/workflow.md\#community-contribution}{community workflow}
submits a clean summary of versions, tests, candidate fixes, and
measured results, while keeping checkpoints, raw tensors, and private
inputs local. Maintainers review new entries and append them to the
public catalog while keeping prior version records intact.

\paragraph{Retrieving and retesting a case.}
At setup, the agent searches the
\href{https://github.com/FreedomIntelligence/NumericBridge/blob/dec3f63f7d7b35b64fabaafd10a9768f2ad2d235/skills/numericbridge/references/workflow.md\#route-community-results}{community service}
by hardware, model, library, and task to prioritize diagnostic checks.
It can test a recommended fix or newer library release as a separate
candidate without changing the user baseline. Reused fixes are always
retested on the user's native stacks, and new measurements extend the
case history across releases.

\paragraph{Contributing upstream.}
When a verified fix resolves a library defect or unsafe default
setting, the agent compares the pinned version against newer releases
and upstream \texttt{main}, then drafts a pull request with the minimal
patch, a small reproducing test, and measured results before and after
the fix. With user permission, NumericBridge maintainers review the
draft and decide whether to submit it upstream
(Section~\ref{sec:upstream}).

\setcounter{totalnumber}{3}
\setcounter{topnumber}{2}
\setcounter{bottomnumber}{2}
\renewcommand{\bottomfraction}{0.48}

\section{Evaluation of NumericBridge}
\label{sec:project-results}

We evaluate NumericBridge on the
\href{https://numericbridge.com/data/search-index.json}{14 December 2026
public catalog} (1,109 cases, 677 issues, and 279 validated repairs).
Section~\ref{sec:poc-setup} defines the setting,
Section~\ref{sec:poc-overview} reports headline effectiveness and root
cause patterns, and Section~\ref{sec:poc-analysis} evaluates each
diagnostic and verification step.

\subsection{Experimental Setting}
\label{sec:poc-setup}

\paragraph{Case selection.}
Catalog wide tables and figures use the 14 December 2026 catalog
(1,109 cases after excluding workflow benchmarks, covering precision
evaluations and repair investigations). Aggregate repair results cover
all 393 paired workloads whose baseline failed acceptance and received
a verified fix across five model families and three hardware regimes
(Table~\ref{tab:verified-repairs}). Mechanistic case studies in
Section~\ref{sec:poc-analysis} and Appendix~\ref{app:cases} draw from
the earlier curated sample (Table~\ref{tab:case-summary-appendix}).

\paragraph{Test suite.}
LLM evaluations use a shared set of two choice probability questions
across inference, SFT, and rule based RL. Diffusion and video
evaluations compare runs from identical checkpoints, prompts, and
initial noise.

\paragraph{Evaluation protocol.}
The coding agent \texttt{gpt-6.1-sol-medium} runs
Section~\ref{sec:method} autonomously under locked
\href{https://github.com/FreedomIntelligence/NumericBridge/blob/dec3f63f7d7b35b64fabaafd10a9768f2ad2d235/skills/precision-compare/references/acceptance.md}{acceptance profiles}
(\texttt{nb-default-v1} for LLMs and \texttt{nb-diffusion-v1} for
diffusion and video). Discrete outputs must match identically, while
key BF16 numerical limits appear directly on
Figure~\ref{fig:before-after-shift}. A \emph{pass} clears tighter
optimization targets, a \emph{gap} meets all acceptance limits, and a
\emph{fail} opens diagnosis. Table~\ref{tab:verified-repairs}
summarizes cross task repair performance with \textbf{Acceptance Met}
(failing baselines restored to \emph{pass} or \emph{gap}) and
\textbf{Error Reduction} (average largest relative error drop per
workload).

\paragraph{Outcome classification.}
The \href{https://numericbridge.com/data/relations.json}{finding register}
groups issues into \emph{confirmed defects} (traced to a concrete read,
write, or operator), \emph{measured discrepancies} (reproduced without
an isolated code cause), and \emph{unconfirmed hypotheses} (reproducer
only), counting each issue once per stage in
Table~\ref{tab:finding-register}.

\subsection{Main Results}
\label{sec:poc-overview}

\begin{table}[!t]
  \centering
  \caption{Repair effectiveness (\%) across all 393 paired workloads
  whose baseline failed numerical acceptance in the 14 December 2026
  catalog, grouped symmetrically by five native model families and
  three hardware regimes. \textbf{Error Reduction} averages the largest
  relative error drop per workload ($N=342$). \textbf{Acceptance Met}
  counts workloads meeting all numerical limits ($N=393$, up from 0.0\%
  at baseline). Within \textbf{Error Reduction}, the highest task score
  in each column is in \textbf{bold}.}
  \label{tab:verified-repairs}
  \begingroup
  \scriptsize
  \setlength{\tabcolsep}{3.5pt}
  \setlength{\aboverulesep}{0pt}
  \setlength{\belowrulesep}{0pt}
  \setlength{\extrarowheight}{1.3pt}
  \begin{tabular}{@{} l | l | c | c c c c c | c c c @{}}
    \toprule
    \multirow{2}{*}{\textbf{Metric}} & \multirow{2}{*}{\textbf{Task}} & \multirow{2}{*}{\textbf{Overall}} & \multicolumn{5}{c|}{\textbf{Model Family}} & \multicolumn{3}{c}{\textbf{Hardware Regime}} \\
    \cline{4-11}
    & & & Qwen & LFM & SmolLM2 & Gemma & Diffusion & GPU--NPU & GPU--GPU & Accel.--CPU \\
    \midrule
    \multirow{4}{*}{\makecell[l]{\textbf{Error}\\\textbf{Red.}\\\textbf{(\%)}}}
      & Inf./Gen. & 81.5 & 81.5 & 80.4 & 76.8 & 73.3 & \textbf{85.4} & 52.3 & 83.2 & 85.2 \\
      & SFT       & 80.6 & 85.1 & 85.7 & 81.6 & 57.5 & 40.0 & 74.4 & 78.1 & 85.3 \\
      & RL        & \textbf{89.8} & \textbf{87.8} & \textbf{93.9} & \textbf{87.7} & \textbf{99.2} & -- & \textbf{79.6} & \textbf{90.5} & \textbf{94.1} \\
    \cline{2-11}
      & \textbf{All} & \textbf{83.5} & 85.0 & \textbf{87.8} & 82.3 & 75.4 & 75.8 & 71.6 & 83.3 & \textbf{87.1} \\
    \midrule
    \multirow{4}{*}{\makecell[l]{\textbf{Accept.}\\\textbf{Met}\\\textbf{(\%)}}}
      & Inf./Gen. & 98.0 & 98.0 & 100.0 & 100.0 & 80.0 & 100.0 & 88.9 & 100.0 & 98.1 \\
      & SFT       & 99.4 & 99.0 & 100.0 & 100.0 & 100.0 & 100.0 & 100.0 & 100.0 & 98.6 \\
      & RL        & 98.4 & 97.3 & 100.0 & 100.0 & 100.0 & -- & 100.0 & 97.1 & 100.0 \\
    \cline{2-11}
      & \textbf{All} & \textbf{98.7} & 98.2 & \textbf{100.0} & \textbf{100.0} & 96.2 & \textbf{100.0} & 97.9 & \textbf{98.9} & 98.8 \\
    \bottomrule
  \end{tabular}
  \endgroup
  \par\vspace{2pt}
  {\footnotesize\raggedright
  \noindent\textit{Note.} Families ($N=393$): \textbf{Qwen} 2.5--3.8
  (225), \textbf{LFM} 2.5--3 (54), \textbf{SmolLM2} (51),
  \textbf{Gemma} 3--4 (26), \textbf{Diffusion} (37, Wan2.1/2.2,
  CogVideoX, SDXL, FLUX, RL N/A ``--''). Hardware: \textbf{GPU--NPU}
  (47), \textbf{GPU--GPU} (186), \textbf{Accel.--CPU} (160).\par}
\end{table}

\paragraph{From diagnosis to verification.}
Table~\ref{tab:verified-repairs} highlights three headline outcomes
across previously failing workloads:
\begin{itemize}[leftmargin=1.4em, itemsep=1.5pt, topsep=2pt, parsep=0pt]
  \item \textbf{Broad acceptance recovery.} NumericBridge restores
  numerical acceptance on \textbf{98.7\%} of failing workloads and cuts
  error by \textbf{83.5\%} on average, with over two fifths also
  clearing tighter \emph{pass} targets.
  \item \textbf{Largest gains in RL.} RL sees the strongest error
  reduction (\textbf{89.8\%}) because resolving a single rollout or
  normalization mismatch stops compounding trajectory drift.
  \item \textbf{Few residual failures.} Only five workloads still fail
  acceptance, all stemming from partial single operator trials rather
  than unresolved diagnosis.
\end{itemize}

\paragraph{Verification by finding type.}
Table~\ref{tab:finding-register} shows that \textbf{localization, not
patch generation, is the primary bottleneck}. Confirmed defects
concentrate in SFT and RL and almost always succeed once tested
(\textbf{98.7\%}). By contrast, unconfirmed hypotheses sit
overwhelmingly in inference where multi layer drift obscures single
causes, few unlocalized discrepancies yield a repair proposal, and none
of the unconfirmed hypotheses pass verification.

\begin{table}[!htbp]
  \centering
  \caption{Diagnosis and verification funnel across all 677 issues in
  the 14 December 2026 catalog, broken down by task and stage
  conversion. Each issue is counted once per stage even when addressed
  by multiple candidate changes.}
  \label{tab:finding-register}
  \begingroup
  \footnotesize
  \setlength{\tabcolsep}{0pt}
  \setlength{\aboverulesep}{0pt}
  \setlength{\belowrulesep}{0pt}
  \setlength{\extrarowheight}{1.5pt}
  \begin{tabular*}{\linewidth}{@{\extracolsep{\fill}} l cccc c cccc @{}}
    \toprule
    \multirow{2}{*}{\textbf{Finding type}} & \multicolumn{4}{c}{\textbf{Issues by Task}} & \multirow{2}{*}{\textbf{Total}} & \multicolumn{4}{c}{\textbf{Verification Funnel}} \\
    \cmidrule(lr){2-5}\cmidrule(lr){7-10}
    & Inference & SFT & RL & Diffusion & & Proposal (\%) & Tested & Fixed & Pass / Tested \\
    \midrule
    Confirmed defects      & 68 & 130 & \textbf{227} & 22 & 447 & 377 (84.3\%) & 230 & 227 & \textbf{98.7\%} \\
    Measured discrepancies & 51 & 96  & 48  & 5  & 200 & 49 (24.5\%)  & 45  & 39  & 86.7\% \\
    Unconfirmed hypotheses & \textbf{28} & 1   & 1   & 0  & 30  & 3 (10.0\%)   & 1   & 0   & 0.0\% \\
    \midrule
    \textbf{Total} & \textbf{147} & \textbf{227} & \textbf{276} & \textbf{27} & \textbf{677} & \textbf{429 (63.4\%)} & \textbf{276} & \textbf{266} & \textbf{96.4\%} \\
    \bottomrule
  \end{tabular*}
  \endgroup
  \par\vspace{2pt}
  {\footnotesize\raggedright
  \noindent\textit{Note.} The 266 resolved issues map to 279 validated
  repairs (248 structured catalog solutions and 31 legacy repairs).\par}
\end{table}

\begin{figure}[!tb]
  \centering
  \includegraphics[width=0.84\linewidth]{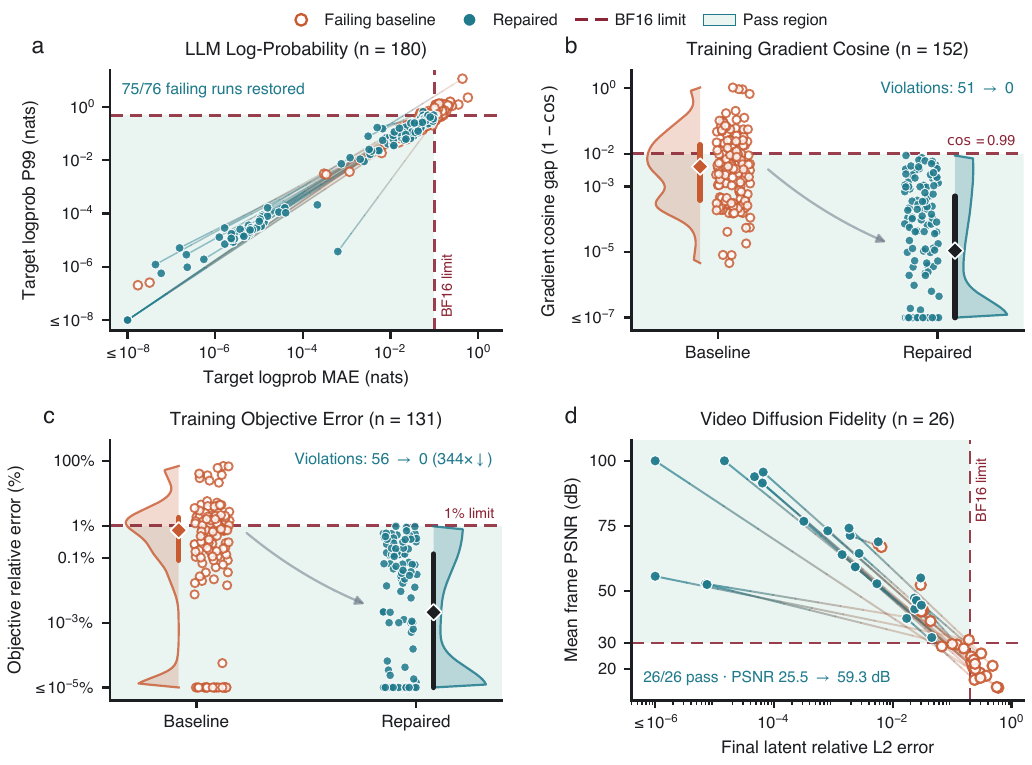}
  \caption{\textbf{Before and after numerical alignment across four
  modalities.} Open coral markers show failing baselines, filled teal
  markers show repaired runs, and dashed crimson lines with shaded
  zones mark locked BF16 bounds (\texttt{nb-default-v1} in a--c,
  \texttt{nb-diffusion-v1} in d). Half violins in (b) and (c) show log
  distributions with interquartile bars and medians.}
  \label{fig:before-after-shift}
\end{figure}

\paragraph{Effects on the workload.}
Figure~\ref{fig:before-after-shift} translates these summary
percentages into physical boundary crossings across all four
modalities. Nearly every failing LLM inference run moves back inside
BF16 log probability bounds, every training gradient and objective
violation drops to zero, and every video diffusion workload enters the
acceptance pass region. Representative per library fixes appear in
Table~\ref{tab:case-summary-appendix}.

\paragraph{Hardware and execution.}
Cross stack discrepancies are neither purely hardware driven nor
strictly low precision arithmetic bugs:
\begin{itemize}[leftmargin=1.4em, itemsep=1.5pt, topsep=2pt, parsep=0pt]
  \item \textbf{Deterministic kernels cover only one slice.}
  Homogeneous GPU pairs account for far more failing baselines than GPU
  and NPU pairs (Table~\ref{tab:verified-repairs}). Across verified
  code patches, two thirds fix silent precision or accumulation
  policies while nearly one third (\textbf{32.3\%}) repair masking,
  layout, or backend routing defects that persist even under
  deterministic arithmetic
  \citep{he2025batchinvariance,zhang2026tbik,zhong2026mismatch}.
  \item \textbf{Lightweight operator policies resolve most cases.}
  Nearly four fifths of matched workloads succeed through runtime
  operator or precision policies at error reductions comparable to full
  code patches. SFT is the notable exception where source patches lead
  because broken loss scaling and masking require code fixes.
\end{itemize}

\subsection{Diagnosing Discrepancies and Verifying Repairs}
\label{sec:poc-analysis}

\begin{figure}[!tb]
  \centering
  \includegraphics[width=0.95\linewidth]{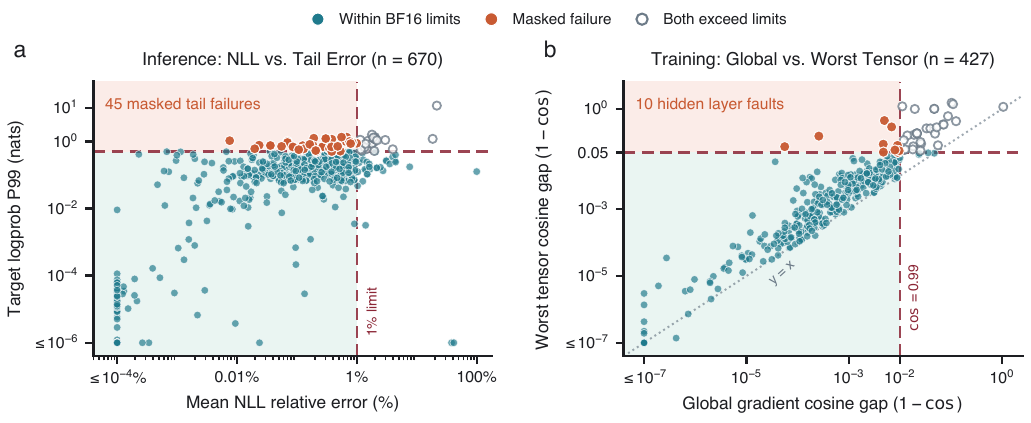}
  \caption{\textbf{Aggregate metrics mask local failures across the
  catalog.} (a)~Mean NLL relative error versus log probability P99
  across 670 inference runs, highlighting 45 masked tail failures.
  (b)~Global versus worst tensor gradient cosine gap across 427
  training runs, highlighting 10 localized layer faults.}
  \label{fig:step01-readings}
\end{figure}

\paragraph{Detecting discrepancies.}
\phantomsection\label{sec:poc-comparison}
Figure~\ref{fig:step01-readings} shows at catalog scale why Step~1
inspects per coordinate tails and individual layers rather than scalar
averages:
\begin{itemize}[leftmargin=1.4em, itemsep=1.5pt, topsep=2pt, parsep=0pt]
  \item \textbf{Mean NLL hides tail errors.} Dozens of inference runs
  clear the mean NLL bound while breaching tail log probability limits
  (Figure~\ref{fig:step01-readings}a), mirroring DeepSeek-V4.1-Flash
  where a tiny mean NLL gap conceals severe per token tail drift.
  \item \textbf{Top-1 agreement hides probability drift.} Runs can
  maintain high top-1 agreement while failing tail probability bounds.
  On Qwen3.8-Flash-Next, fixed prefix replay exposes a severe ranking
  mismatch hidden by a full forward pass, which disappears after
  patching the checkpoint loader (Appendix~\ref{app:case-loader}).
  \item \textbf{Global cosine hides broken layers and scale bugs.}
  Training runs can pass global gradient cosine while failing badly on
  their worst individual tensor (Figure~\ref{fig:step01-readings}b) or
  violating gradient norm ratio checks.
\end{itemize}

\paragraph{Isolating execution effects.}
\phantomsection\label{sec:within-stack}
Controlling runtime variation comes before blaming code
\citep{xie2025fprev,yuan2025inference}. In controlled catalog checks,
almost every same stack repeat reproduces exact zero error while cross
stack gaps exceed repeat noise. Yet single device execution choices can
still outweigh cross device differences: changing prefill chunking on
Gemma~4~12B shifts the K/V cache more within a single GPU or NPU than
across them, and enabling deterministic execution on 910C eliminates
restart drift on Qwen3.5-9B.

\begin{figure}[!tb]
  \centering
  \includegraphics[width=0.95\linewidth]{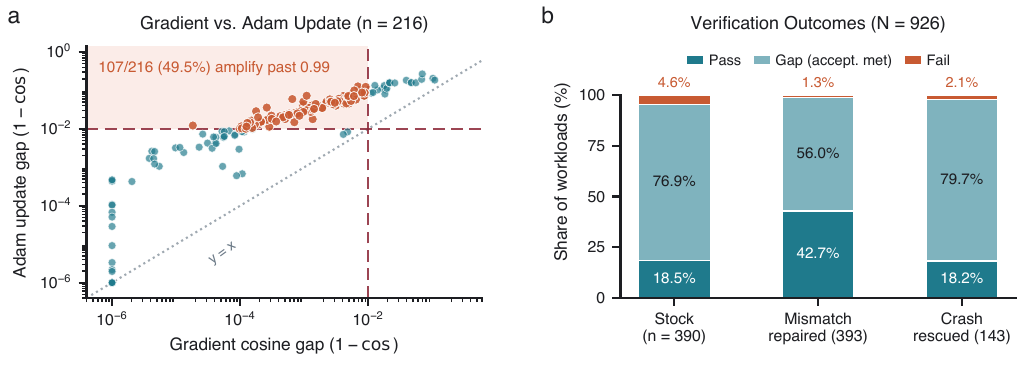}
  \caption{\textbf{Optimizer amplification and catalog wide outcomes.}
  (a)~Gradient versus Adam update gap across 216 training runs, showing
  107 runs diverging past tolerance despite aligned gradients.
  (b)~Formal verdict breakdown across all 926 judged workloads covering
  stock baselines, repaired mismatches, and rescued crashes.}
  \label{fig:within-stack-controls}
\end{figure}

Adaptive optimizers also amplify tiny gradient gaps across training
steps. Across Adam training evaluations
(Figure~\ref{fig:within-stack-controls}a), nearly half of runs
(\textbf{49.5\%}) keep strong gradient alignment yet diverge beyond
tolerance in stored parameter updates, matching multi step LoRA runs on
H200 and 910C whose parameter gap grows steadily despite near identical
gradients.

\paragraph{Verifying candidate repairs.}
\phantomsection\label{sec:verified-outcomes}
Replaying the full original workload in Step~3 verifies three practical
properties beyond isolated unit tests:
\begin{itemize}[leftmargin=1.4em, itemsep=1.5pt, topsep=2pt, parsep=0pt]
  \item \textbf{Rescuing crashes alongside numerical drift.} Across all
  formally judged workloads (Figure~\ref{fig:within-stack-controls}b),
  NumericBridge restores numerical acceptance on failing baselines and
  rescues \textbf{97.9\%} of native crashes whose baseline could not
  run, mostly through code patches.
  \item \textbf{Exposing compound bugs.} Fixing a first defect often
  unmasks a second: in PEFT, restoring a missing LoRA bias still leaves
  measurable logit drift until FP32 accumulation clears the residual
  (Appendix~\ref{app:case-peft}). Likewise, all five remaining failures
  in Table~\ref{tab:verified-repairs} came from partial single operator
  trials.
  \item \textbf{Guarding end to end accuracy and speed.} Local operator
  gains against FP64 can diverge on the full workload, as on
  Gemma~4~31B where an RMSNorm change improves average error yet
  worsens tail error (Appendix~\ref{app:case-gemma}), or stay
  unconfirmed without replay (Qwen3.6-35B-A3B). On Qwen3.8-27B,
  retaining FP32 in triangular inversion clears BF16 bounds while
  preserving latency and prefill throughput
  (Appendix~\ref{app:case-solve}).
\end{itemize}

\paragraph{Documenting a repair.}
\phantomsection\label{sec:poc-delivery}
Every verification report records residual numerical gaps alongside a
portable regression test (Table~\ref{tab:case-summary-appendix}),
distinguishing resolved defects from expected low precision remainders
on workloads such as Qwen3.5-2B SFT and MindSpeed RMSNorm. Once merged
upstream, as in
\href{https://github.com/huggingface/transformers/pull/51042}{Transformers PR~\#51042}
(Section~\ref{sec:upstream}), these regression checks let teams verify
newer software releases without repeating diagnosis
(Section~\ref{sec:community}).

\clearpage
\section{Upstream contributions}
\label{sec:upstream}

By 16 December 2026, NumericBridge contributors had submitted 45 pull and
merge requests to 21 upstream projects. Maintainers had merged three fixes
(Table~\ref{tab:upstream-contributions}). Hugging Face released our
checkpoint-loading fix in
\href{https://github.com/huggingface/transformers/releases/tag/v5.24.1}{Transformers~5.24.1}.
Users running PyTorch~2.9 can obtain the fix by upgrading \mbox{Transformers}
without applying a local patch.

\paragraph{Checkpoint loading in Transformers.}
On PyTorch~2.9, the unpatched loader treats strided slices of packed expert
weights as contiguous blocks. In a CPU test on a $4\times4$ tensor, rank~0
reads rows 0 and 1 instead of 0 and 2.
\href{https://github.com/huggingface/transformers/pull/51042}{PR~\#51042}
corrects the row selection. All 16 CPU sharding tests pass, up from 13.
In a separate Qwen3.8-Flash-Next test with a local patch to Transformers~5.20.2,
the sampled weights match the checkpoint on all eight NPU ranks. Top-1 agreement
between the GPU and NPU stacks rises from 2/32 to 31/32 on the same fixed
prefixes (Appendix~\ref{app:case-loader}).

\paragraph{Attention masking in AReaL.}
SmolLM2 cannot score actions when AReaL passes a dictionary as the mask
for single-rank Llama attention.
\href{https://github.com/areal-project/areal/pull/2139}{PR~\#2139}
removes the mask while preserving trajectory boundaries. In two CPU tests,
packed and separate runs yield matching logits, losses, and gradients
with and without gradient checkpointing. With the fix, SmolLM2 returns
28 finite action scores and completes one GRPO update on each GPU
(H200 and RTX~5090).

\paragraph{Model initialization in Megatron Bridge.}
The RL example omits the callback that loads pretrained weights for the
training policy. \href{https://github.com/nvidia-nemo/megatron-bridge/pull/7351}{PR~\#7351}
passes the callback to the model builder. All four CPU tests pass, including
a new test that checks whether the builder receives the callback.
A separate component test records zero calls to the loader before the fix
and one afterward.

\begingroup
\newcommand{\nbproj}[1]{\leavevmode{\sffamily\fontseries{bx}\selectfont\color{reportink}#1}}
\newcommand{\nbpr}[2]{\href{https://github.com/#1/pull/#2}{\texttt{\##2}}}
\newcommand{\nbmr}[1]{\href{https://gitcode.com/Ascend/MindSpeed-LLM/merge_requests/#1}{\texttt{!#1}}}
\newcommand{\nbslai}{\raisebox{-.15em}{\includegraphics[height=1.05em]{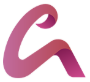}}\kern.3em}
\newcommand{\nbautokernel}{\raisebox{-.15em}{\includegraphics[trim=0 0 268bp 0,clip,height=1.05em]{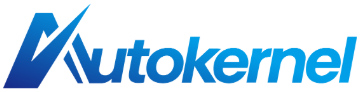}}\kern.3em}
\newcommand{\nbempty}{\leavevmode{\color{reportslate!65}\textendash}}
\begin{table}[!htbp]
  \centering
  \caption{\href{https://numericbridge.com/\#/upstream}{Upstream submissions}
    as of 16 December 2026.
    The table links to 43 GitHub pull requests and two GitCode
    merge requests. \protect\nbslai denotes Shenzhen Loop Area Institute,
    and \protect\nbautokernel denotes Autokernel.}
  \label{tab:upstream-contributions}
  \footnotesize
  \linespread{1.12}\selectfont
  \setlength{\tabcolsep}{5pt}
  \setlength{\extrarowheight}{0.5pt}
  \setlength{\aboverulesep}{0pt}
  \setlength{\belowrulesep}{0pt}
  \begin{tabularx}{\linewidth}{ll>{\raggedright\arraybackslash}X
    >{\raggedright\arraybackslash}Xr}
    \arrayrulecolor{reportink}\toprule[0.9pt]
    \rowcolor{reportslate!13}
    \nbproj{Project} & \nbproj{Merged} & \nbproj{Under review} &
    \nbproj{Archived} & \nbproj{Total} \\
    \arrayrulecolor{reportslate!75}\midrule[0.65pt]
    \rowcolor{reportteal!6}
    \nbproj{Transformers} & \nbslai\nbpr{huggingface/transformers}{51042}
      & \nbautokernel\nbpr{huggingface/transformers}{52008}\textsuperscript{*},
        \nbautokernel\nbpr{huggingface/transformers}{52009}\textsuperscript{*}
      & \nbslai\nbpr{huggingface/transformers}{52010}, \nbslai\nbpr{huggingface/transformers}{52011},
        \nbautokernel\nbpr{huggingface/transformers}{52012}, \nbautokernel\nbpr{huggingface/transformers}{52042} & 7 \\
    \rowcolor{reportteal!6}
    \nbproj{AReaL} & \nbslai\nbpr{areal-project/areal}{2139} & \nbempty & \nbempty & 1 \\
    \rowcolor{reportteal!6}
    \nbproj{Megatron Bridge} & \nbautokernel\nbpr{nvidia-nemo/megatron-bridge}{7351}
      & \nbautokernel\nbpr{nvidia-nemo/megatron-bridge}{7341} & \nbempty & 2 \\
    \arrayrulecolor{reportslate!50}\midrule[0.45pt]
    \nbproj{Accelerate} & \nbempty & \nbautokernel\nbpr{huggingface/accelerate}{4641} & \nbempty & 1 \\
    \rowcolor{reportslate!5}
    \nbproj{Axolotl} & \nbempty & \nbslai\nbpr{axolotl-ai-cloud/axolotl}{4358},
      \nbslai\nbpr{axolotl-ai-cloud/axolotl}{4359}, \nbautokernel\nbpr{axolotl-ai-cloud/axolotl}{4360}
      & \nbempty & 3 \\
    \nbproj{Diffusers} & \nbempty & \nbslai\nbpr{huggingface/diffusers}{15584},
      \nbslai\nbpr{huggingface/diffusers}{15612} & \nbempty & 2 \\
    \rowcolor{reportslate!5}
    \nbproj{FlashInfer} & \nbempty & \nbslai\nbpr{flashinfer-ai/flashinfer}{10052},
      \nbslai\nbpr{flashinfer-ai/flashinfer}{10053}, \nbslai\nbpr{flashinfer-ai/flashinfer}{10054}
      & \nbempty & 3 \\
    \nbproj{LlamaFactory} & \nbempty & \nbslai\nbpr{hiyouga/llamafactory}{11112},
      \nbautokernel\nbpr{hiyouga/llamafactory}{11113}, \nbautokernel\nbpr{hiyouga/llamafactory}{11118}
      & \nbempty & 3 \\
    \rowcolor{reportslate!5}
    \nbproj{LMDeploy} & \nbempty & \nbslai\nbpr{internlm/lmdeploy}{5297} & \nbempty & 1 \\
    \nbproj{Megatron-LM} & \nbempty & \nbslai\nbpr{nvidia/megatron-lm}{10509} & \nbempty & 1 \\
    \rowcolor{reportslate!5}
    \nbproj{MindSpeed-LLM} & \nbempty & \nbslai\nbmr{5240}, \nbslai\nbmr{5241} & \nbempty & 2 \\
    \nbproj{ms-swift} & \nbempty & \nbautokernel\nbpr{modelscope/ms-swift}{10770},
      \nbautokernel\nbpr{modelscope/ms-swift}{10772}, \nbslai\nbpr{modelscope/ms-swift}{10780},
      \nbautokernel\nbpr{modelscope/ms-swift}{10794} & \nbempty & 4 \\
    \rowcolor{reportslate!5}
    \nbproj{NeMo RL} & \nbempty & \nbslai\nbpr{nvidia-nemo/rl}{5695} & \nbempty & 1 \\
    \nbproj{OpenRLHF} & \nbempty & \nbautokernel\nbpr{openrlhf/openrlhf}{1487},
      \nbslai\nbpr{openrlhf/openrlhf}{1488}, \nbslai\nbpr{openrlhf/openrlhf}{1489} & \nbempty & 3 \\
    \rowcolor{reportslate!5}
    \nbproj{PEFT} & \nbempty & \nbautokernel\nbpr{huggingface/peft}{4324}\textsuperscript{*},
      \nbautokernel\nbpr{huggingface/peft}{4344} & \nbempty & 2 \\
    \nbproj{ROLL} & \nbempty & \nbautokernel\nbpr{alibaba/roll}{2}, \nbslai\nbpr{alibaba/roll}{7},
      \nbautokernel\nbpr{alibaba/roll}{16} & \nbempty & 3 \\
    \rowcolor{reportslate!5}
    \nbproj{SGLang} & \nbempty & \nbslai\nbpr{sgl-project/sglang}{57684},
      \nbslai\nbpr{sgl-project/sglang}{58263} & \nbempty & 2 \\
    \nbproj{slime} & \nbempty & \nbslai\nbpr{thudm/slime}{2632} & \nbempty & 1 \\
    \rowcolor{reportslate!5}
    \nbproj{Transformer Engine} & \nbempty & \nbempty & \nbautokernel\nbpr{nvidia/transformerengine}{4085} & 1 \\
    \nbproj{vLLM} & \nbempty & \nbslai\nbpr{vllm-project/vllm}{73652} & \nbempty & 1 \\
    \rowcolor{reportslate!5}
    \nbproj{vLLM Ascend} & \nbempty & \nbempty & \nbslai\nbpr{vllm-project/vllm-ascend}{23191} & 1 \\
    \arrayrulecolor{reportslate!75}\midrule[0.65pt]
    \nbproj{21 projects} & \textbf{3} & \textbf{36} & \textbf{6} & \textbf{45} \\
    \arrayrulecolor{reportink}\bottomrule[0.9pt]
  \end{tabularx}
  \par\smallskip
  \begin{minipage}{\linewidth}
    \footnotesize
    \textsuperscript{*} Of the 36 submissions listed as under review, 33 were
    open. After the three starred PRs closed, discussion continued in
    \href{https://github.com/huggingface/transformers/issues/52020}{Transformers issue~\#52020}
    and \href{https://github.com/huggingface/peft/issues/4325}{PEFT issue~\#4325}.
  \end{minipage}
\end{table}
\endgroup

\section{An Open Community for Sharing Diagnostic Findings}
\label{sec:community}

In the \href{\reportcommunityurl}{NumericBridge community}, users with
limited NPU experience can report a discrepancy with a GPU baseline
without first identifying its cause. AI infrastructure engineers can
use the reported configuration to reproduce the discrepancy, contribute
a regression test, and propose a fix. Other users can then ask a coding
agent to test the fix on their own GPU and NPU stacks.
By 16 December 2026, contributors had documented
\href{https://numericbridge.com/\#/cases}{1,109 cases}, 677 issues, and
\href{https://numericbridge.com/\#/repairs}{279 validated repairs}.

\begingroup
\setlength{\parskip}{3.5pt plus 1pt minus 0.5pt}
\subsection{Reusing a Case Across Deployments}
\label{sec:community-motivation}

Users and agents can search the case library by model, hardware,
software library, and task. A user running Qwen3.8-Flash-Next on
Ascend~910C might ask, ``Do I still need my local loader patch after
upgrading to Transformers~5.24.1?'' The agent can retrieve the
\href{https://numericbridge.com/\#/cases/case-evaluation-qwen38-native-inference-20261106}{original inference case},
which reports a mismatch in next-token predictions between the 910C
and an NVIDIA H200. A
\href{https://raw.githubusercontent.com/FreedomIntelligence/NumericBridge/c694701af433d33aae44faf84434558b65f1dea0/community/site/data/paper-results.json}{follow-up test}
shows that patching the checkpoint loader in Transformers~5.20.2
improves agreement. The upstream fix ships with version~5.24.1
(Section~\ref{sec:upstream}).

The agent can test the new release without the local patch.
It first runs the existing
\href{https://github.com/huggingface/transformers/pull/51042}{CPU regression test}
to check which rows the loader reads from a sharded tensor. On the
user's stacks, it compares sampled weights with the checkpoint and
measures next-token agreement on a fixed set of local prefixes
(Appendix~\ref{app:case-loader}). If the release meets the user's
criteria, the user can remove the patch for this configuration.
If predictions still differ beyond tolerance, the user can share the
results to help others investigate the remaining discrepancy.

\vspace{-3pt}
\subsection{Contributing to the Case Library}
\label{sec:community-steps}

\begingroup
\setlength{\columnsep}{1.2em}
\begin{wrapfigure}[12]{r}{.46\linewidth}
  \vspace{-\intextsep}
  \centering
  \includegraphics[width=0.94\linewidth]{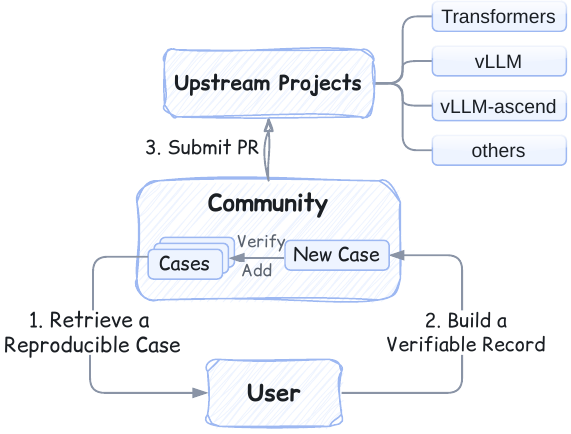}
  \captionsetup{format=hang,justification=raggedright}
  \caption{A user contributes a new case. NumericBridge
  maintainers decide whether to submit a proposed fix upstream.}
  \label{fig:community-case-flow}
\end{wrapfigure}
Figure~\ref{fig:community-case-flow} follows a contributor who
reuses a test, shares a new measurement, and proposes a fix for
an upstream library.

\noindent\begin{minipage}[t]{\linewidth}
\begin{itemize}[leftmargin=1.4em, itemsep=1.5pt, topsep=2pt, parsep=0pt]
    \item \textbf{Retrieve a case.} Find a test for the same symptom and
    check which versions of the library the contributor tested.
    \item \textbf{Share a result.} Add the result from another configuration
    to the existing case or create a new case for a distinct issue.
    \item \textbf{Propose a fix.} Supply a regression test and compare
    results on the same workload before and after the change.
\end{itemize}
\end{minipage}\par

\paragraph{Sharing a measurement.}
Contributors can report a passing or failing result without proposing
a fix. They record the model revision, hardware, software versions,
and test procedure, then compare the observed result with the expected
one. If the inputs are private, contributors can share a small example
that reproduces the failure. For instance, the $4\times4$ tensor and the
row selection rule in Section~\ref{sec:upstream} let other teams test
the loader on a CPU without access to the original checkpoint.\par
\endgroup

\vspace{-2pt}
\paragraph{Reviewing a contribution.}
With the user's consent, the agent
\href{https://github.com/FreedomIntelligence/NumericBridge/blob/dec3f63f7d7b35b64fabaafd10a9768f2ad2d235/community/numeric-workflow-integration.md}{submits a summary}
to NumericBridge for review. Private inputs, checkpoints, and raw logs
remain local. Maintainers preserve earlier measurements when adding
new results so that users can compare configurations. If the
agent also drafts a pull request for a library defect, NumericBridge
maintainers review the evidence and decide whether to submit the fix
upstream (Section~\ref{sec:knowledge-base}).

\vspace{-2pt}
\paragraph{Supporting an existing pull request.}
Contributors who encounter a known defect can cite the same upstream
pull request in separate case reports. For example, the actor trainer in
\href{https://numericbridge.com/evidence/submissions/qwen3-openrlhf-h200-cpu-replay-20261214-openrlhf-eager-optional-vllm.json}{OpenRLHF~0.9.6}
and \href{https://numericbridge.com/evidence/submissions/qwen25-openrlhf-rtx5090-cpu-refill-eager-trainer-vllm-import.json}{0.9.9}
imports vLLM even when the workload does not use it. Deferring the
import lets the trainer start without vLLM in both configurations.
The \href{https://numericbridge.com/data/search-index.json}{case library}
links 14 cases to \href{https://github.com/OpenRLHF/OpenRLHF/pull/1487}{OpenRLHF PR~\#1487}
(Table~\ref{tab:upstream-contributions}). Ten of these cases provide
additional evidence without a new pull request draft.
\endgroup

\begingroup
\setlength{\parskip}{3.5pt plus 1pt minus 0.5pt}
\vspace{-4pt}
\section{Conclusion and Discussion}
\label{sec:conclusion}

NumericBridge lets users with limited NPU experience specify what to
compare against a GPU baseline and delegate the investigation to a
coding agent. Given a single natural-language request, the agent can
autonomously adapt both environments and run experiments to diagnose
numerical discrepancies. It can then implement a fix, verify it on the
user's workload, and draft an upstream pull request. Through the open
\href{\reportcommunityurl}{NumericBridge community}, AI infrastructure
engineers can search \hyperref[sec:community]{1,109 cases} for relevant
tests and fixes, then share results from new configurations.
These tests remain useful after a fix ships. Now that
\href{https://github.com/huggingface/transformers/releases/tag/v5.24.1}{Transformers~5.24.1}
includes our checkpoint-loading fix, teams can rerun the shared tests
on their own stacks to decide whether they still need a local patch.

In future work, we will track which fixes remain effective as models,
libraries, and hardware change. For each new library release, we will
rerun the original test without the local patch. If the discrepancy
recurs, we will test the recorded fix. We will also evaluate whether
reusing community cases helps agents resolve discrepancies faster and
with fewer tokens.
\endgroup

\clearpage
\begingroup
\setlength{\bibsep}{9.4pt plus .4pt minus .4pt}
\brokenpenalty=10000
\bibliography{references}
\endgroup

\clearpage
\appendix

\section{Representative cases and reproduction settings}
\label{app:cases}

The cases below describe representative workloads, the controls used to
isolate discrepancies, and the results of rerunning the workloads.
Table~\ref{tab:case-summary-appendix} collects the per-case measurements
across five libraries that complement the catalog-wide aggregate results
in Table~\ref{tab:verified-repairs}. The linked records provide run
versions, input identifiers, and additional measurements.

\begin{table}[!htbp]
  \centering
  \caption{Representative case-level repairs across five libraries. Each
  row reports a workload rerun or regression test from the deep-dive
  studies in Section~\ref{sec:poc-analysis} and Appendix~\ref{app:cases}.
  $d(\cdot)$ denotes the maximum absolute difference between paired values.}
  \label{tab:case-summary-appendix}
  \scriptsize
  \setlength{\tabcolsep}{3.0pt}
  \renewcommand{\arraystretch}{1.05}
  \begin{tabular}{@{} l l l l l r r r l @{}}
    \toprule
    \multirow{2}{*}{Task} & \multirow{2}{*}{Library} & \multirow{2}{*}{Mechanism} & \multirow{2}{*}{Workload} & \multirow{2}{*}{Metric ($N$)} & \multicolumn{3}{c}{Measured effect} & \multirow{2}{*}{Resolution} \\
    \cmidrule(lr){6-8}
    & & & & & Before & After & Change & \\
    \midrule
    \multirow{2}{*}{Inf.}
      & Transformers & Expert weights & Qwen3.8 (H200/910C) & Top-1 (32) & 2/32 & \textbf{31/32} & $+29$ & Patch \\
      & PEFT 0.20 & LoRA bias & Qwen3.5-9B (H200) & $d(z)$ (19.9M) & 0.3125 & \textbf{0} & exact & Backport \\
    \midrule
    \multirow{4}{*}{SFT}
      & Transformers & Loss scaling & Qwen3.5-2B (B200/910C) & Grad RMSE (65.5K) & $1.67\times10^{-2}$ & $\mathbf{5.80\times10^{-5}}$ & $288\times\downarrow$ & Config \\
      & Transformers & Backward divisor & LFM2.5-1.2B (910C) & $d(g)$ (81.9K) & --- & $1.87\times10^{-7}$ & --- & Config \\
      & Transformers & Label masking & Qwen3.5-0.8B (B200/910C) & EOS targets (100) & 0/100 & \textbf{100/100} & $+100$ & Patch \\
      & PyTorch 2.3 & ASGD schedule & Qwen3.5-9B (H200) & $d(\theta)$ (1.67M) & $3.27\times10^{-4}$ & $\mathbf{2.79\times10^{-9}}$ & $1.2\times10^{5}\times\downarrow$ & Backport \\
    \midrule
    \multirow{5}{*}{RL}
      & \multirow{3}{*}{MindSpeed} & \multirow{3}{*}{RMSNorm $1+\gamma$} & \multirow{3}{*}{Qwen3.5-9B (GPU/910C)} & MAE $(\log p)$ (32) & 10.64 & \textbf{0.026} & $-99.8\%$ & \multirow{3}{*}{Patch} \\
      & & & & $d(\log p)$ (32) & 13.95 & \textbf{0.113} & $-99.2\%$ & \\
      & & & & Grad cosine (448) & 0.0718 & \textbf{0.9987} & $+0.927$ & \\
    \cmidrule(l){2-9}
      & TRL 1.18 & GRPO row order & LFM3-1.7B (910C) & $d(\log p)$ (308) & 0.276 & \textbf{0} & exact & Patch \\
      & TRL 0.7.10 & PPO masking & GPT-2 test (CPU) & $d(\Delta\theta)$ (1,113) & $6.68\times10^{-4}$ & $\mathbf{3.73\times10^{-9}}$ & $1.8\times10^5\times\downarrow$ & Backport \\
    \bottomrule
  \end{tabular}
  \par\vspace{2pt}
  {\footnotesize\raggedright
  \noindent\textit{Note.} $z$, $g$, $\theta$, and $\Delta\theta$ denote logits,
  gradients, parameters, and updates. Log probabilities are in nats.
  $N$ counts paired observations. The MindSpeed cosine uses 448 rank views
  of selected gradients before clipping. The archive groups NVIDIA H20Z
  under H200. For \href{https://github.com/FreedomIntelligence/NumericBridge/blob/a0a4519000e50c6cbbd55eb5e82ba0158fee47a1/community/site/evidence/submissions/lfm25-12b-sft-20261120.json}{LFM2.5},
  only the corrected run reports $d(g)$ against an FP64 loss reference;
  the maximum gradient difference of $3.90\times10^{-2}$ compares native
  runs with divisors 34 and 1.\par}
\end{table}

\subsection{Inference and model outputs}

\subsubsection{Qwen3.8-Flash-Next: strided expert weight reads}
\label{app:case-loader}
The \href{https://github.com/FreedomIntelligence/NumericBridge/blob/c694701af433d33aae44faf84434558b65f1dea0/reports/qwen38-precision-report.md}{inference study}
uses the same checkpoint with automatic placement on GPU and eight-way
tensor parallelism on Ascend 910C. In the full-forward comparison, the two
stacks agree on the top-ranked token at 254 of 264 positions. A separate
repair test uses 32 fixed histories. Both stacks receive the same history
at each position, so the next-token comparison does not depend on what
either stack generated previously.

The local repair corrects how the loader reads strided slices of packed
expert weights. After the change, sampled weights on all eight Ascend ranks
match the expected checkpoint bytes. Top-1 agreement at the same 32
positions rises from 2/32 to 31/32. In the
\href{https://raw.githubusercontent.com/FreedomIntelligence/NumericBridge/c694701af433d33aae44faf84434558b65f1dea0/community/site/data/paper-results.json}{held-out evaluation},
both stacks score the same four candidate answers on each of nine questions
by summing the log probabilities of the answer tokens. Each ranks the
correct candidate first on six questions, and their first choices coincide
on five. The corresponding upstream fix merged as
\href{https://github.com/huggingface/transformers/pull/51042}{Transformers PR \#51042}.
Its separate CPU regression improves from 13/16 to 16/16 passing cases
(Section~\ref{sec:upstream}).

\subsubsection{PEFT: bias accumulation in single-adapter composition}
\label{app:case-peft}
The \href{https://github.com/FreedomIntelligence/NumericBridge/blob/d1770d6482a9370701d1c3ac1baf41c209cfaddd/community/site/evidence/peft-0200-qwen35-lora-bias-20261024.md}{PEFT 0.20.0 regression}
starts from a Qwen3.5-9B-Base LoRA adapter trained for three steps on H200.
Composing the adapter with unit weight and unit scaling should preserve
its output. To check that identity, the experiment reloads the same adapter
and compares logits at all 80 positions across two held-out text passages,
covering 19,865,600 logit coordinates.

The original composition omitted the learned bias. Backporting PEFT
\#3844 restores the bias term and reduces the maximum logit difference
from 0.3125 to 0.125, but still fails the identity check. The affected layer
receives identical inputs and LoRA factors. Its bias accumulator, however,
rounds the FP32 bias to BF16 before the final cast. Accumulating in FP32
restores exact agreement at all measured logit coordinates. The result
covers single-adapter composition on the two cache-off text forwards.

\subsubsection{Qwen3.8-27B: triangular inverse precision}
\label{app:case-solve}
The \href{https://numericbridge.com/evidence/submissions/qwen38-27b-bf16-text-910c-b200-20261124.json}{BF16 inference task}
compares vLLM-Ascend on 910C with vLLM on B200 at 200 targets across 100 fixed
histories. The stock configurations yield a target log-probability MAE of
0.1221 nats and a P99 of 0.9992 nats. Running both sides synchronously
in-process without operator overrides yields 0.1037 and 0.4673 nats, the
baseline used to evaluate the precision candidate.

The layer-0 replay on 910C uses four single-chunk histories with zero initial
state. It compares casting the Gated DeltaNet triangular inverse $T$ to BF16
before the WY update $u$ with keeping $T$ in FP32. Against FP64, retaining
FP32 lowers the maximum absolute error of $T$ from $1.95\times10^{-3}$ to
$1.27\times10^{-7}$, and the mean absolute error of $u$ from
$5.95\times10^{-5}$ to $5.47\times10^{-10}$. With the candidate installed,
the workload rerun reaches 0.0942 and 0.3150 nats, passing the default
alignment criteria. In paired timing on 910C, median operator latency falls
from 441.9 to 431.7~$\mu$s, while workload prefill throughput changes from
143.86 to 143.41 tokens per second.

\subsubsection{Gemma 4 31B: output rounding and task-level trade-offs}
\label{app:case-gemma}
In \href{https://numericbridge.com/evidence/submissions/gemma4-bf16-910c-b200-20261124.json}{100 BF16 prefill histories},
native runs on 910C and B200 agree on all top-ranked tokens. The MAE of
0.0633 nats and P99 of 0.4835 nats meet the default criteria. On the captured
layer-0 input of shape $56\times5376$, the tested RMSNorm variants have
relative RMSE of about 0.001682 against FP64, close to the error obtained by
rounding the reference output to BF16. In the B200 workload rerun, one
candidate lowers MAE from 0.0579 to 0.0566 nats but increases P99 from 0.3653
to 0.4521 nats. Each of these changes is measured against that candidate's
B200 rerun baseline.

\subsection{Supervised fine-tuning and parameter updates}

\subsubsection{Qwen3.5-2B: normalization over an accumulation window}
\label{app:case-sft}
The \href{https://github.com/FreedomIntelligence/NumericBridge/blob/c694701af433d33aae44faf84434558b65f1dea0/community/site/evidence/submissions/qwen35-2b-sft-token-mean-20261120.json}{fine-tuning task}
uses the same Qwen3.5-2B checkpoint on B200 and 910C. It runs one AdamW
update over 100 events containing 200 valid target tokens, split into 34
microbatches. The last microbatch has only two target tokens. The experiment
compares gradients and stored updates across 65,536 coordinates in two
LoRA matrices.

Averaging the loss by microbatch gives equal weight to microbatches with
different numbers of valid tokens. The candidate divides the sum of the
losses by the valid-token count across the accumulation window. It also
removes a second division by 34 during the 910C backward pass while leaving
the number of microbatches unchanged. On the same batch, cross-stack gradient
RMSE falls from $1.67\times10^{-2}$ to $5.80\times10^{-5}$, but the maximum
stored update difference remains near $6\times10^{-4}$. The record also
uses an independent FP64 loss calculation to check the normalization and
backward scaling.

\subsubsection{ASGD: backporting the multi-tensor learning-rate schedule}
\label{app:case-asgd}
The \href{https://raw.githubusercontent.com/FreedomIntelligence/NumericBridge/a0a4519000e50c6cbbd55eb5e82ba0158fee47a1/community/site/evidence/pytorch-asgd-qwen35-9b-20261024.json}{ASGD regression}
loads the PyTorch 2.3 optimizer source under PyTorch 2.9 on H200. It compares
the historical single-tensor path, the original multi-tensor path, and the
multi-tensor path with PyTorch \#126375 backported. All three train the same
Qwen3.5-9B-Base LoRA workload for three steps with matched starts and inputs.
The backport makes the multi-tensor path follow the same learning-rate
schedule as the single-tensor control.

Comparing the 557,056 stored trainable values at each step gives 1,671,168
parameter observations. Relative to the single-tensor control, the maximum
stored parameter difference falls from $3.27\times10^{-4}$ to
$2.79\times10^{-9}$ (Table~\ref{tab:case-summary-appendix}). Comparing the actual
step increments yields a maximum difference of $3.26\times10^{-4}$ before
and $1.86\times10^{-9}$ after the backport.

\subsection{Reinforcement learning scores and updates}

\subsubsection{GRPO: controlling row order on the shared first batch}
\label{app:case-grpo}
The \href{https://github.com/FreedomIntelligence/NumericBridge/blob/c694701af433d33aae44faf84434558b65f1dea0/community/site/evidence/submissions/trl-1182-lfm3-17b-multitoken-grpo-910c-b200-20261120.json}{LFM3-1.7B experiment}
runs native GRPO on 910C and B200, with and without preserving row order
between old-policy scoring and learner recomputation. The two 910C runs
share 40 generated sequences and 308 action tokens in the first batch.
Before any update, rollout and old-policy scores are unchanged on those
tokens. After aligning the learner's row order, the maximum absolute gap
between learner and old-policy log probabilities falls from 0.276 nats to zero.

The runs generate their own trajectories after the common first batch.
Across the full 910C trajectories, unintended first-pass clipping affects
16 of 5,686 action tokens in the original run and 0 of 1,715 in the candidate
run. Both B200 runs record zero unintended first-pass clips. Differences
between rollout and old-policy scores remain on both stacks.

\subsubsection{PPO: masking after reward whitening}
\label{app:case-ppo}
The \href{https://raw.githubusercontent.com/FreedomIntelligence/NumericBridge/a0a4519000e50c6cbbd55eb5e82ba0158fee47a1/community/site/evidence/trl-ppo-whitening-tail-round3.md}{TRL 0.7.10 regression}
uses a small GPT-2 model on CPU to compare a native PPO step against an
independent calculation with the same inputs, responses, and initial state.
The original implementation masks padding before whitening the rewards.
Whitening turns zero rewards at padded positions into nonzero values,
which can affect returns for valid actions. The change reapplies the mask
after whitening.

In an auxiliary FP64 check, the maximum return error across six valid
tokens falls from 0.218 to zero. Rerunning the native PPO step with the
same change reduces the maximum absolute error in the stored SGD update
across 1,113 parameters from $6.68\times10^{-4}$ to $3.73\times10^{-9}$.

\end{document}